\pdfoutput=1

\documentclass[11pt]{article}

\usepackage[preprint]{acl}

\usepackage{times}
\usepackage{latexsym}
\usepackage{amsmath}
\usepackage{graphicx}
\usepackage{inconsolata}
\usepackage{multirow}
\usepackage{tabularx}
\usepackage{algorithm}
\usepackage[noEnd=True]{algpseudocodex}
\usepackage{tcolorbox}
\tcbuselibrary{skins, breakable, theorems}
\usepackage{comment}
\usepackage{booktabs}
\usepackage{makecell}
\usepackage{subcaption}
\usepackage{fancybox}
\usepackage{fancyvrb}
\usepackage{multirow}
\usepackage{xcolor}
\usepackage[normalem]{ulem}
\usepackage{amssymb}
\usepackage{booktabs}
\usepackage{multirow}
\usepackage{graphicx}
\usepackage{fontawesome5}
\usepackage{xcolor}      
\usepackage{xspace}      
\usepackage[table]{xcolor}

\usepackage[T1]{fontenc}

\usepackage[utf8]{inputenc}
\usepackage{booktabs}
\newenvironment{packeditemize}{
\begin{list}{$\bullet$}{
\setlength{\labelwidth}{6pt}
\setlength{\itemsep}{0pt}
\setlength{\leftmargin}{\labelwidth}
\addtolength{\leftmargin}{\labelsep}
\setlength{\parindent}{0pt}
\setlength{\listparindent}{\parindent}
\setlength{\parsep}{0pt}
\setlength{\topsep}{3pt}}}{\end{list}}

\title{Are Engrams in Large Language Models the Same?}
\author{%
  Xiaoce Wang$^{1*}$\quad
  Weihan Meng$^{1*}$\quad
  Junxiao Yang$^{1}$\quad
  Han Zhong$^{2}$\quad
  Minlie Huang$^{1\dagger}$\\[4pt]
  \normalfont\normalsize $^{1}$Tsinghua University\qquad
  $^{2}$Shanghai Jiao Tong University \\
  \texttt{wangxc23@mails.tsinghua.edu.cn}
}
\hypersetup{
  pdftitle={Are Engrams in Large Language Models the Same?},
  pdfauthor={Xiaoce Wang, Weihan Meng, Junxiao Yang, Han Zhong, Minlie Huang}
}

\begin{document}

\makeatletter
\let\aclTitleBlock\@maketitle
\renewcommand{\@maketitle}{%
  \aclTitleBlock
  \noindent\begin{minipage}{\textwidth}
    \captionsetup{type=figure}
    \centering
    \includegraphics[width=.94\linewidth]{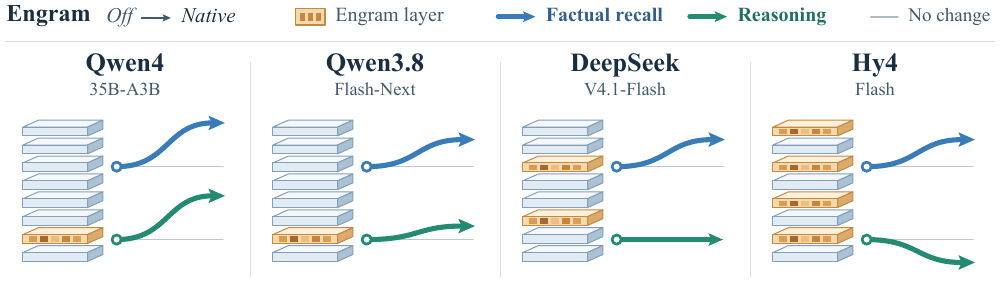}
    \caption{\textbf{Does Engram play the same role across models?}
    Arrows show how enabling Engram changes performance on TriviaQA (blue) and the two reasoning benchmarks (green) relative to each model's \textit{Off} baseline (gray). Arrow heights are qualitative. Gold blocks mark Engram layers in each schematic stack.}
    \label{fig:engram-models}
  \end{minipage}\par\medskip\vspace{\baselineskip}
}
\makeatother
\maketitle

\begingroup
\renewcommand{\thefootnote}{\fnsymbol{footnote}}
\footnotetext[1]{Equal contribution.}
\footnotetext[2]{Corresponding author.}
\endgroup

\begin{abstract}
Many recent large language models have adopted conditional memory modules similar to DeepSeek's Engram. But do they play the same role across models? Their effects on reasoning differ sharply. Surprisingly, shuffling Engram entries leaves reasoning accuracy nearly unchanged on average, with moderate drops in both Qwen models and consistent gains for Hy4-Flash. This indicates that current LLMs with Engrams \textbf{may not need correct Engram contents} for reasoning. We propose two explanations. Some models may rely primarily on \textbf{the component shared across Engram outputs}. Replacing Engram tables with precomputed means can substantially reduce the model's memory footprint. In others, \textbf{local cues from Engram may override conclusions} reached earlier. Consistent with this hypothesis, weakening Engram when the model attends to distant tokens improves Hy4-Flash's accuracy on MMLU-Pro. This paper raises the question of whether current Engram design and training make full use of the information specific to each entry.
\end{abstract}
\section{Introduction}
\label{sec:introduction}

Recent large language models (LLMs) from various labs and companies have adopted variants of Engram~\citep{qiu2026design,qwen2026qwen4,deepseek2026v41flash,tencent2026hy4flash,liu2026scaling}, a form of conditional memory that can improve factual recall~\citep{cheng2026engram}.
Consider a name that appears in many different contexts. Each time the model encounters it, Engram retrieves a vector from a table indexed by the most recent tokens, or $n$-gram. In principle, this lookup can spare the model the work of reconstructing familiar patterns and leave more of its layers available for reasoning.
Since mid-2026, several studies have examined how to train these tables and when they help smaller models at inference time~\citep{bi2026conditional,hu2026augmenting}.
Less is known about how large models use Engram after pretraining with it. Does Engram improve both factual recall and reasoning in these models? Do similar memory tables serve the same purpose across models?

We first evaluate four pretrained LLMs with and without Engram (Figure~\ref{fig:engram-models}). Engram improves factual recall on TriviaQA in all four. On MMLU-Pro and GPQA-Diamond, Qwen4 relies heavily on Engram, Qwen3.8 and DeepSeek-V4.1-Flash are much less sensitive to it, and Hy4-Flash performs better without it.
But does relying on Engram mean needing the correct entry for each $n$-gram? To find out, we randomly reassign entries to $n$-grams in both Qwen models and Hy4-Flash.
On both reasoning benchmarks, shuffling recovers over 90\% of the accuracy Qwen4 loses when we disable Engram (Figure~\ref{fig:shuffle-accuracy}).
Across the three models and both benchmarks, average accuracy is 16.4 percentage points higher with shuffled entries than with Engram disabled.
\textbf{Average reasoning accuracy is nearly identical with shuffled and correct entries.}
Notably, Hy4-Flash scores highest with shuffled entries on both benchmarks.
These results suggest that current Engram designs and training methods may not fully exploit $n$-gram-specific information during reasoning.

We hypothesize that some models tolerate shuffling because they rely on \textbf{the component shared across Engram outputs}.
On fixed reasoning traces, replacing Engram's output with its mean changes MMLU-Pro accuracy by less than one percentage point in all three models. The mean restores most predictions changed by disabling Engram in Qwen4 but few in Hy4-Flash, suggesting weaker reliance in the latter.
Architecture may partly explain this difference. Convolution strengthens the shared component in both Qwen models, while partial cancellation weakens it in Hy4-Flash's deeper layers.
Yet Qwen4 relies far more on Engram than Qwen3.8 despite the same design and similarly strong shared components. For next-token prediction, Qwen4 draws input-specific information mainly from the direct branch and Qwen3.8 from the convolutional branch. Both models can save memory by storing precomputed means in place of the Engram table.

Hy4-Flash's gains suggest a \textbf{local--global conflict}. Holding the reasoning trace fixed, we find that shuffling lookups only in the answer prompt helps Hy4-Flash select the correct option it already identified. If local cues override earlier reasoning, weakening them should reduce these errors. We test this prediction with a gate that gives Engram less weight as attention shifts to distant tokens. On MMLU-Pro, the gate roughly halves such errors.

We make three contributions.
\begin{packeditemize}
    \item We concisely evaluate Engram's effects across four pretrained LLMs.
    \item We show that models can remain functional even when Engram retrieves the wrong entries.
    \item We propose \emph{shared component dominance} and \emph{local--global conflict} to explain why shuffling can preserve or even improve accuracy.
\end{packeditemize}

\begin{table*}[t]
\centering
\begingroup
\footnotesize
\setlength{\tabcolsep}{2pt}
\renewcommand{\arraystretch}{1.25}
\begin{tabular*}{\textwidth}{@{\extracolsep{\fill}}l*{12}{r}@{}}
\toprule
& \multicolumn{4}{c}{\textbf{TriviaQA} (EM, \%)} & \multicolumn{4}{c}{\textbf{MMLU-Pro} (Accuracy, \%)} & \multicolumn{4}{c}{\textbf{GPQA-Diamond} (Accuracy, \%)} \\
\cmidrule(lr){2-5}\cmidrule(lr){6-9}\cmidrule(lr){10-13}
Model & \textit{Native} & \textit{Off} & $\Delta$ & $\Delta_{\mathrm{CoT}}$ & \textit{Native} & \textit{Off} & $\Delta$ & $\Delta_{\mathrm{CoT}}$ & \textit{Native} & \textit{Off} & $\Delta$ & $\Delta_{\mathrm{CoT}}$ \\
\midrule
Qwen4 & 52.5 & 2.8 & $\boldsymbol{+49.7}$ & $\boldsymbol{-1{,}901}$ & 82.3 & 33.0 & $\boldsymbol{+49.3}$ & $\boldsymbol{-2{,}229}$ & 78.5 & 31.1 & $\boldsymbol{+47.5}$ & $\boldsymbol{-1{,}005}$ \\
Qwen3.8 & 78.9 & 66.3 & $\boldsymbol{+12.6}$ & $-527$ & 85.4 & 84.3 & $+1.1$ & $\boldsymbol{+25}$ & 82.3 & 78.0 & $+4.3$ & $\boldsymbol{-3}$ \\
DeepSeek & 80.3 & 66.6 & $+13.7$ & $-746$ & 85.2 & 84.9 & $+0.3$ & $-107$ & 83.5 & 84.1 & $-0.6$ & $-40$ \\
Hy4-Flash & 75.8 & 60.5 & $+15.3$ & $\boldsymbol{-447}$ & 71.4 & 76.3 & $\boldsymbol{-4.9}$ & $-94$ & 81.4 & 84.6 & $\boldsymbol{-3.2}$ & $-14$ \\
\bottomrule
\end{tabular*}
\endgroup
\caption{We compute \textit{Native} $-$ \textit{Off} before rounding for scores ($\Delta$, percentage points) and mean CoT length ($\Delta_{\mathrm{CoT}}$, tokens). Bold marks the maximum and minimum in each difference column.}
\label{tab:engram-on-off}
\end{table*}

\section{Related Work}
\label{sec:related-work}

\paragraph{Conditional memory.}
Standard Transformers repeatedly compute representations of recurring token sequences, such as named entities and common expressions \citep{geva2023dissecting,ghandeharioun2024patchscopes}.
Much of this computation could potentially be avoided by storing and retrieving these representations directly.
Earlier work explored this idea through $n$-gram embeddings~\citep{roy2022ngrammer,huang2025overtokenized,yu2025scone,liu2026scaling}.
\citet{cheng2026engram} introduced Engram, which adds $n$-gram lookup to selected Transformer blocks.
In the original design, Engram retrieves embeddings for the $n$-grams ending at position $t$ and concatenates them into a vector $e_t$.
Within each residual stream, a gate compares the hidden state $h_t\in\mathbb{R}^d$ with the key $W_K e_t$ to scale the value $W_V e_t$.
The gated value $u_t$ and the final update $w_t$ are given by
\[
\begin{aligned}
u_t &= \sigma\!\left(\frac{R(h_t)^\top R(W_K e_t)}{\sqrt{d}}\right) W_V e_t,\\
w_t &= u_t + \operatorname{SiLU}\!\left(\operatorname{Conv}(R(U))_t\right),
\end{aligned}
\]
where $R$ denotes RMSNorm and $\sigma$ the sigmoid function.
The direct branch passes $u_t$ through unchanged, while the convolutional branch mixes nearby gated values in $U=(u_1,\ldots,u_T)$ using a short depthwise causal convolution.
Engram adds their sum $w_t$ to $h_t$ before attention.
The design aims to improve factual recall while reserving more of the network's depth for reasoning.

\paragraph{How models use Engram.}
Prior studies on small language models suggest that the benefits of Engram vary considerably across tasks, training settings, and even individual examples~\citep[see Appendix~\ref{app:related-work} for details]{hu2026augmenting}.
For example, \citet{bi2026conditional} found that adding memory helped the model solve some scientific reasoning problems but hurt its performance on others.
However, a systematic comparison of how large language models pretrained with Engram use this memory is still lacking.

\section{Differing Effects of Engrams}
\label{sec:phenomenon}

A variety of recent models use external memory modules similar to Engram~\citep{cheng2026engram}. Nevertheless, do they actually serve the same claimed function of factual memory on different backbones and model architectures?

\subsection{Models and Benchmarks}
\label{sec:models-benchmarks}

\paragraph{Models.}
We study four models with Engram-style memory~\citep{cheng2026engram}.
Qwen3.8-Flash-Next~\citep{qiu2026design} and Qwen4-35B-A3B~\citep{qwen2026qwen4} use this memory in one layer, DeepSeek-V4.1-Flash~\citep{deepseek2026v41flash} in two, and Hy4-Flash~\citep{tencent2026hy4flash} in four.
For each input, we run the same checkpoint with Engram enabled (\textit{Native}) and with all Engram outputs set to zero (\textit{Off}).

\paragraph{Benchmarks.}
We evaluate factual recall on TriviaQA~\citep{joshi2017triviaqa}, general reasoning on MMLU-Pro~\citep{wang2024mmlupro}, and scientific reasoning on GPQA-Diamond~\citep{rein2024gpqa}.
We report exact match (EM) for freely generated answers on TriviaQA and multiple-choice accuracy on MMLU-Pro and GPQA-Diamond.
On all three benchmarks, we also report mean chain-of-thought (CoT) length in tokens.
Appendix~\ref{app:evaluation-protocols} details the evaluation protocol and Appendix~\ref{app:licences} lists model and dataset licences.

\subsection{Engrams Do Not Function the Same}
\label{sec:differing-effects}

\paragraph{Consistent gains on TriviaQA.}
With Engram enabled, all four models answer more TriviaQA questions correctly and use fewer tokens on average (Table~\ref{tab:engram-on-off}).
This pattern suggests that Engram helps all four models recall facts more efficiently.

\paragraph{Diverging effects on reasoning tasks.}
The same three patterns emerge on MMLU-Pro and GPQA-Diamond.
DeepSeek achieves nearly identical accuracy with Engram enabled and disabled.
Both Qwen models benefit from enabling Engram, with much larger gains for Qwen4 than for Qwen3.8.
Interestingly, Hy4 performs slightly better with Engram disabled.
These results suggest that Engram may play different roles across models, but what exactly is its function?

\section{Are Real Contents Necessary?}
\label{sec:necessary}

\subsection{Disrupting the Engram}
\label{sec:disrupting-engram}

To test how much the correct entries matter, we introduce a third setting, \textit{Shuffle}, in which we randomly reassign Engram entries to $n$-grams. We compare \textit{Native}, \textit{Off} and \textit{Shuffle} on both Qwen models and Hy4-Flash. For TriviaQA, we now score four candidate answers per question. See Appendix~\ref{app:engram-shuffle} for the permutation and scoring procedure.

\subsection{Results and Analysis}
\label{sec:disruption-results}

\begin{figure}[htbp]
    \centering
    \IfFileExists{figures/shuffle-accuracy.pdf}{%
        \includegraphics[width=\linewidth]{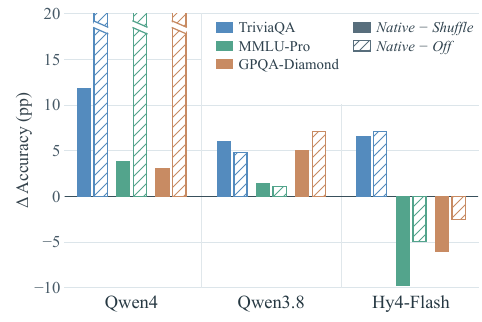}%
    }{%
        \fbox{\texttt{figures/shuffle-accuracy.pdf}}%
    }
    \caption{Accuracy drop relative to \textit{Native}, capped at 20 percentage points. Negative values indicate gains.}
    \label{fig:shuffle-accuracy}
\end{figure}

\begin{table*}[!t]
    \centering
    \begingroup
    \footnotesize
    \setlength{\tabcolsep}{2pt}
    \renewcommand{\arraystretch}{1.10}
    \begin{tabular*}{\textwidth}{@{\extracolsep{\fill}}llr*{9}{r}@{}}
    \toprule
    & & WikiText & \multicolumn{3}{c}{MMLU-Pro} & \multicolumn{3}{c}{GPQA-Diamond} & \multicolumn{3}{c}{TriviaQA} \\
    \cmidrule(lr){3-3}\cmidrule(lr){4-6}\cmidrule(lr){7-9}\cmidrule(l){10-12}
    Model & Setting & NLL $\downarrow$ & \textit{Native} & \textit{Off} & \textit{Shuffle} & \textit{Native} & \textit{Off} & \textit{Shuffle} & \textit{Native} & \textit{Off} & \textit{Shuffle} \\
    \midrule
    \multirow{3}{*}{Qwen4} & \textit{Native} & \textbf{2.500} & \underline{82.0} & 72.2 & \textbf{82.2} & \underline{\textbf{81.31}} & 79.29 & 78.28 & \underline{94.46} & 94.97 & \textbf{95.79} \\
     & \textit{Off} & 4.819 & 54.8 & \underline{33.7} & 52.8 & 38.89 & \underline{34.34} & 37.37 & 86.45 & \underline{60.78} & 79.47 \\
     & \textit{Shuffle} & 2.727 & 78.0 & 69.0 & \underline{78.2} & \textbf{81.31} & 73.74 & \underline{78.28} & 87.37 & 81.52 & \underline{82.65} \\
    \midrule
    \multirow{3}{*}{Qwen3.8} & \textit{Native} & \textbf{1.913} & \underline{85.3} & \textbf{85.5} & 85.2 & \underline{\textbf{85.86}} & 81.82 & 81.82 & \underline{93.94} & 94.76 & \textbf{95.17} \\
     & \textit{Off} & 2.422 & 84.5 & \underline{84.2} & 84.2 & 82.83 & \underline{78.79} & 78.79 & 89.94 & \underline{89.12} & 89.73 \\
     & \textit{Shuffle} & 2.452 & 84.7 & 83.6 & \underline{83.9} & 83.84 & 79.80 & \underline{80.81} & 88.60 & 87.68 & \underline{87.89} \\
    \midrule
    \multirow{3}{*}{Hy4-Flash} & \textit{Native} & \textbf{2.865} & \underline{71.3} & 78.7 & \textbf{82.8} & \underline{83.33} & 84.85 & 84.85 & \underline{93.12} & 92.81 & \textbf{94.66} \\
     & \textit{Off} & 2.976 & 68.7 & \underline{76.2} & 80.0 & 84.34 & \underline{85.86} & 87.88 & 88.91 & \underline{86.04} & 88.40 \\
     & \textit{Shuffle} & 3.612 & 68.3 & 76.4 & \underline{81.0} & 86.36 & 88.89 & \underline{\textbf{89.39}} & 86.96 & 84.80 & \underline{86.55} \\
    \bottomrule
    \end{tabular*}
    \endgroup
    \caption{WikiText loss (nats per token) and QA accuracy (\%). Rows give the Engram setting for language modeling and CoT generation. Columns within each QA benchmark give the readout setting. Underlined scores use the same setting at both stages. Bold marks the best result per model and benchmark.}
    \label{tab:engram-generation-readout}
\end{table*}

On MMLU-Pro and GPQA-Diamond, Qwen4's accuracy drops sharply when we disable Engram but only modestly when we shuffle its entries (Figure~\ref{fig:shuffle-accuracy}). For Qwen3.8, the two interventions have similar effects. Hy4-Flash achieves its highest accuracy with \textit{Shuffle} on both benchmarks.

On TriviaQA, shuffling hurts all three models. On the two reasoning benchmarks, however, the gains for Hy4-Flash more than offset the losses for both Qwen models.

Giving each model and benchmark equal weight, we find that average reasoning accuracy rises slightly from 81.52\% with \textit{Native} to 81.93\% with \textit{Shuffle}.

\textbf{Even when retrieving incorrect entries, models retain most of their reasoning performance, with some even performing better.} This raises the question of whether current Engram architectures and training methods make full use of the associations learned during pretraining.

\section{A Deeper Analysis of Engrams}
\label{sec:components}

If retrieving the correct entries is not always necessary, what does Engram contribute to reasoning? We first examine what shuffling preserves and then ask why it can sometimes even improve accuracy\IfFileExists{figures/engram-mechanisms.pdf}{ (Figure~\ref{fig:engram-mechanisms})}{}.

In this section, we first save the CoTs each model generates under \textit{Native}, \textit{Off}, and \textit{Shuffle}. We then ask the model to choose an answer based on the question and a saved CoT. We call this step \emph{readout} (Appendix~\ref{app:engram-shuffle}). We vary the readout setting while holding the CoT fixed. Table~\ref{tab:engram-generation-readout} reports WikiText loss and all nine generation--readout combinations. Appendix~\ref{app:shuffle-rates} also tests partial shuffling at readout.

\subsection{Dependence on Shared Components}
\label{sec:shared-components}

\begin{figure*}[t]
    \centering
    \IfFileExists{figures/shared-components.pdf}{%
        \includegraphics[width=.4114\textwidth]{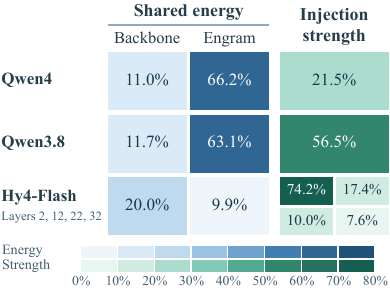}%
    }{\makebox[.4114\textwidth]{\fbox{\texttt{shared-components.pdf}}}}%
    \hfill
    \includegraphics[width=.5676\textwidth]{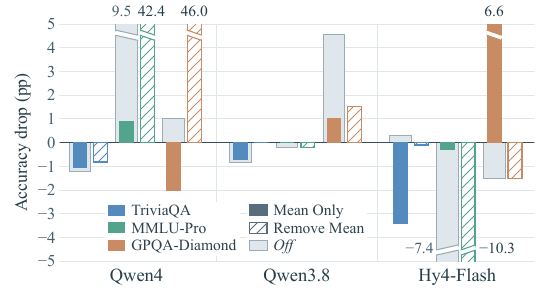}%
    \caption{\textbf{Left.} Shared energy averaged equally across modules and residual streams (blue) and the size of the Engram vector relative to the residual stream at each layer (green). \textbf{Right.} Accuracy drop from \textit{Native} on fixed \textit{Native} CoTs. Pale bars show \textit{Off}, solid bars show \textit{Mean Only}, and hatched bars show \textit{Remove Mean}. Negative values indicate gains. Bars clipped at $\pm5$ points are labeled.}
    \label{fig:shared-components}
\end{figure*}

\paragraph{Defining shared components.}
If different Engram entries lead to similar outputs, shuffling may preserve what they have in common. For each layer and residual stream, we average the vectors that Engram adds to the backbone across tokens in WikiText~\citep{merity2017pointer}. We call this mean $\mu$ the \emph{shared component}. On held-out passages, we use $\mu$ to approximate each output vector. The percentage reduction in squared error relative to using zero measures \emph{shared energy} (Appendix~\ref{app:shared-components}).

\paragraph{Reliance on shared components.}
We compare three readout settings on \textit{Native} CoTs. Alongside \textit{Native} and \textit{Off}, we test \textit{Mean Only}, which replaces Engram's output at every token with the corresponding mean $\mu$.
In each model and benchmark combination where \textit{Off} lowers accuracy, \textit{Mean Only} recovers most of the loss (Figure~\ref{fig:shared-components}, right). Some losses involve only a few questions (Appendix~\ref{app:accuracy-recovery}). Since similar accuracies can hide different predictions, we also compare answers question by question on MMLU-Pro. Among the answers that change under \textit{Off}, we count how often \textit{Mean Only} restores the \textit{Native} choice.

\begin{table}[htbp]
    \centering
    \footnotesize
    \setlength{\tabcolsep}{2.5pt}
    \renewcommand{\arraystretch}{1.18}
    \begin{tabular*}{\columnwidth}{@{\extracolsep{\fill}}lrrr@{}}
    \toprule
    & \multicolumn{3}{c}{\textit{Native} predictions restored} \\
    \cmidrule(lr){2-4}
    Model & All & Correct & Incorrect \\
    \midrule
    Qwen4     & 122/148 & 95/102 & 27/46 \\
    Qwen3.8   & 6/17    & 2/6    & 4/11 \\
    Hy4-Flash & 19/149  & 14/20  & 5/129 \\
    \bottomrule
    \end{tabular*}
    \caption{MMLU-Pro answers restored by \textit{Mean Only} out of those changed by \textit{Off}, grouped by whether the original \textit{Native} answer was correct.}
    \label{tab:mean-recovery}
\end{table}

Disabling Engram changes almost as many answers in Qwen4 as in Hy4-Flash, but very few in Qwen3.8 (Table~\ref{tab:mean-recovery}). The mean restores most of Qwen4's original choices. This means that it may act as a learned bias that helps Qwen4 use its own reasoning. In Hy4-Flash, the mean also recovers most of the lost correct answers, yet rarely restores an originally incorrect choice.

\paragraph{Sensitivity to input-dependent signals.}
All three models pass four residual streams from one layer to the next. This multi-stream design is common to Hyper-Connections~\citep{zhu2025hyper, xie2025mhc}. Engram adds a separate vector to each stream. To test how much the models rely on input-specific information, we select the stream with the lowest shared energy in each Engram layer and replace its Engram output with Gaussian noise matched in mean and variance (Appendix~\ref{app:shared-interventions}). Accuracy changes little in all three models, yet on MMLU-Pro Hy4-Flash switches answers much more often than either Qwen model (Table~\ref{tab:stream-replacement}), suggesting that it uses more information carried outside the shared component.

\begin{table}[!htbp]
    \centering
    \footnotesize
    \setlength{\tabcolsep}{2pt}
    \renewcommand{\arraystretch}{1.18}
    \begin{tabular*}{\columnwidth}{@{\extracolsep{\fill}}lrrrr@{}}
    \toprule
     & \multicolumn{2}{c}{MMLU-Pro} & GPQA-Diamond & TriviaQA \\
    \cmidrule(lr){2-3}
    Model & Changed & $\Delta$Acc & $\Delta$Acc & $\Delta$Acc \\
    \midrule
    Qwen4     & 3.1\% & $+0.10$ & $-0.51$ & $+0.62$ \\
    Qwen3.8   & 1.6\% & $-0.20$ & $+2.02$ & $+1.03$ \\
    Hy4-Flash & 13.5\% & $-1.40$ & $-1.01$ & $-0.51$ \\
    \bottomrule
    \end{tabular*}
    \caption{Replacing the Engram output in one stream per layer with noise. We report the share of MMLU-Pro answers that change and accuracy changes in percentage points relative to \textit{Native} readout.}
    \label{tab:stream-replacement}
\end{table}

These experiments suggest that the prominence of shared components is different across models, requiring a further analysis of the architecture of different Engrams.

\IfFileExists{figures/engram-mechanisms.pdf}{%
    \begin{figure*}[!t]
        \centering
        \includegraphics[width=\textwidth]{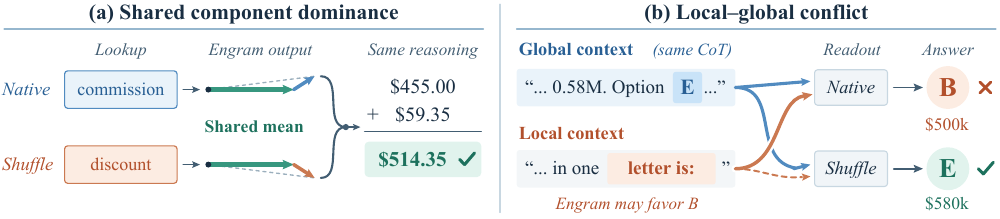}
        \caption{Two possible effects of shuffling. (a) Different lookups can yield the same reasoning when the shared component dominates Engram's output. The lookup words are illustrative. (b) Weakening a local cue can help the model follow its earlier conclusion.}
        \label{fig:engram-mechanisms}
    \end{figure*}%
}{}

\subsection{Mechanistics of Shared Components}
\label{sec:shared-mechanisms}

\begin{figure}[htbp]
    \centering
    \IfFileExists{figures/engram-stages.pdf}{%
        \includegraphics[width=\columnwidth]{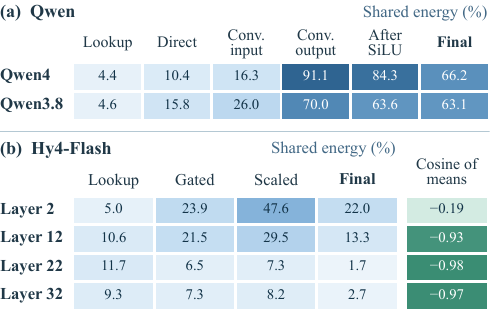}%
    }{%
        \fbox{\parbox[c][.61\columnwidth][c]{.96\columnwidth}{\centering\texttt{engram-stages.pdf}}}%
    }
    \caption{Shared energy (\%) from table lookup to the final Engram output in (a) layer 2 of both Qwen models and (b) each Engram layer of Hy4-Flash. Green cells show the cosine similarity between the means of the gated and scaled terms.}
    \label{fig:engram-stages}
\end{figure}

\paragraph{Where do the differences arise?}
To locate the gap in shared energy and its function, we compare all three models at layer 2, where each has an Engram module. The embeddings retrieved from the Engram tables have similarly low shared energy. By the time Engram adds its output to the backbone, shared energy is much higher in both Qwen models than in Hy4-Flash (Figure~\ref{fig:engram-stages}).

In both Qwen models, Engram sums the outputs of two branches. The direct branch returns a gated value vector. The other applies a short convolution to the normalized gated values, followed by SiLU. Shared energy rises the most during convolution, before SiLU. Filters with weights of the same sign can average out variation across positions while retaining a common signal. Appendix~\ref{app:conv-shared-energy} derives conditions under which this increases shared energy. 

Hy4-Flash instead adds two terms derived from the same value vector $v_t$. The gated term $g_t v_t$ uses an input-dependent gate. The scaled term $b\odot v_t$ uses weights shared across tokens. To see whether their shared components reinforce or offset each other, we concatenate the four stream means for each term and compute their cosine similarity. In the deeper Engram layers, the means point in nearly opposite directions. The two terms partly cancel, leaving the final Engram output with lower shared energy than either term alone. This architectural difference may help explain how the models utilize the shared components differently, as the shared energy is much weaker in Hy4-Flash.

We observe both patterns when we pretrain a 300M-parameter Transformer with a 100M-parameter Engram (Appendix~\ref{sec:training}). As training progresses, the convolutional branch develops a stronger shared component and its mean increasingly offsets that of the direct branch.

\paragraph{Similar architectures, different uses.}
The two Qwen models share the same Engram architecture and have similar levels of shared energy (Figure~\ref{fig:engram-stages}). Yet disabling Engram hurts Qwen4 far more than Qwen3.8 on all three benchmarks (Table~\ref{tab:engram-on-off}). One possibility is that the two models rely on different branches. To test this in language modeling, we replace the output of one branch at a time with its mean and measure the change in next-token loss on held-out WikiText passages (Appendix~\ref{app:answer-readout}).

\begin{table}[!htbp]
    \centering
    \footnotesize
    \setlength{\tabcolsep}{3pt}
    \begin{tabular*}{\columnwidth}{@{\extracolsep{\fill}}lrr@{}}
    \toprule
    Branch replaced by its mean & Qwen4 & Qwen3.8 \\
    \midrule
    Neither (\textit{Native}) & 2.500 & 1.913 \\
    Convolutional & \textbf{2.511} & 2.476 \\
    Direct & 2.946 & \textbf{1.957} \\
    Both (\textit{Mean Only}) & 3.108 & 2.520 \\
    \bottomrule
    \end{tabular*}
    \caption{WikiText loss (nats per token). Bold marks the smaller loss increase when we fix one branch.}
    \label{tab:branch-means}
\end{table}

For Qwen4, loss rises sharply when we replace the direct branch's output with its mean, but barely changes when we do the same for the convolutional branch. For Qwen3.8, the pattern is reversed (Table~\ref{tab:branch-means}). Qwen4 thus relies mainly on the direct branch for input-specific information, whereas Qwen3.8 relies mainly on the convolutional branch. This gap may explain why disabling Engram affects the two models differently.

\paragraph{Inference with limited memory.}
Both Qwen models retain most of their reasoning accuracy even when Engram retrieves the wrong entries. This suggests that we could save memory at deployment by replacing Engram with four precomputed mean vectors. On fixed \textit{Native} CoTs, this changes MMLU-Pro accuracy by less than one percentage point in either model (Figure~\ref{fig:shared-components}). The replacement saves about 30\% of baseline GPU memory if the table resides on GPUs and tens of GiB of host RAM if it resides on the CPU (Table~\ref{tab:readout-cost}).

\begin{table}[!htbp]
    \centering
    \footnotesize
    \setlength{\tabcolsep}{2pt}
    \begin{tabular*}{\columnwidth}{@{\extracolsep{\fill}}lrrr@{}}
    \toprule
    & \multicolumn{1}{c}{Table on GPU} & \multicolumn{2}{c}{Table on CPU} \\
    \cmidrule(lr){2-2}\cmidrule(l){3-4}
    Model & Per GPU & Per GPU & Host RAM \\
    \midrule
    Qwen4   & 9.58 (31.7\%)  & 0.07 & 38.15 \\
    Qwen3.8 & 23.91 (27.4\%) & 0.10 & 95.37 \\
    \bottomrule
    \end{tabular*}
    \caption{Savings in GPU memory per device after warm-up and total pinned host RAM (GiB) for \textit{Mean Only} relative to \textit{Native}.}
    \label{tab:readout-cost}
\end{table}

Preserving a shared component may help explain why some models tolerate shuffling. Yet on Hy4-Flash's MMLU-Pro CoTs, \textit{Mean Only} barely changes accuracy, while \textit{Shuffle} improves it substantially. Why does Hy4-Flash benefit from shuffling that breaks the normal behavior?

\subsection{Tracing the Gains from Shuffling}
\label{sec:local-global-conflict}

\paragraph{A reversal in performance.}
Hy4-Flash's loss on WikiText rises from \textit{Native} to \textit{Off} to \textit{Shuffle}.
Accuracy increases in the same order on both reasoning benchmarks (Table~\ref{tab:engram-generation-readout}).
Shuffling hurts next-token prediction on WikiText, yet it helps when the next token is the answer.

\paragraph{Following the CoT at readout.}
On MMLU-Pro, shuffling only during CoT generation lowers Hy4-Flash's accuracy, whereas shuffling only at readout improves it (Table~\ref{tab:engram-generation-readout}).
With the same answer prompt but no CoT, shuffling instead lowers accuracy (Appendix~\ref{app:cot-endpoints}).
The gain thus appears to depend on the CoT. Shuffling only the value lookup also improves readout (Appendix~\ref{app:gate-value}).

We next examine the conclusions of Hy4-Flash's \textit{Native} CoTs.
When a CoT explicitly states an answer, we compare it with the model's final choice (Appendices~\ref{app:answer-readout} and~\ref{app:stated-answers}).
Table~\ref{tab:hy4-stated-readout} shows that under \textit{Native}, Hy4-Flash often selects the wrong option even after stating the correct one in its CoT.
Shuffling at readout sharply reduces these errors.
This suggests that shuffling improves accuracy in part by helping Hy4-Flash select the answer it has already identified in its CoT.

\begin{table}[!htbp]
    \centering
    \footnotesize
    \setlength{\tabcolsep}{1.6pt}
    \begin{tabular*}{\columnwidth}{@{\extracolsep{\fill}}lrrrr@{}}
    \toprule
    & \multicolumn{3}{c}{Correct in CoT} & \multicolumn{1}{c@{}}{Wrong in CoT} \\
    \cmidrule(lr){2-4}\cmidrule(l){5-5}
    Readout & Errors & Chose A--C & Chose D--J & Repeated \\
    \midrule
    \textit{Native} & 90/486 & 85 & 5 & 35/41 \\
    \enspace Gold A--C & 13/165 & 12 & 1 & --- \\
    \enspace Gold D--J & 77/321 & 73 & 4 & --- \\
    \midrule
    \textit{Off} & 31/486 & 29 & 2 & 40/41 \\
    \textit{Shuffle} & 15/486 & 13 & 2 & 40/41 \\
    Gated & 44/486 & 43 & 1 & 35/41 \\
    \bottomrule
    \end{tabular*}
    \caption{Hy4-Flash on MMLU-Pro with fixed \textit{Native} CoTs. We group errors by the letter chosen and split the \textit{Native} row by gold label. ``Repeated'' counts matches to an incorrect CoT answer.}
    \label{tab:hy4-stated-readout}
\end{table}

\paragraph{The local--global conflict hypothesis.}
When Hy4-Flash states the correct answer in its CoT but selects a different option under \textit{Native}, it almost always chooses A, B or C (Table~\ref{tab:hy4-stated-readout}).
We swap option labels and update the CoT references (Appendix~\ref{app:label-swap}).
Hy4-Flash recovers more often when the new correct label is in A--C than in D--J (Table~\ref{tab:hy4-local-retrieval}a).

A language model given only the prompt ``The final answer in one letter is'' may already favor some letters over others.
Since the final $n$-grams trigger the same Engram lookups across questions, we hypothesize that these lookups amplify a preference for A--C.
Holding the text fixed, we shuffle lookups only in the answer suffix.
Readout errors fall sharply, and the gap in error rates between label groups nearly disappears.
Shuffling an equally long span immediately before the suffix leaves the gap intact (Table~\ref{tab:hy4-local-retrieval}b).

\begin{table}[!htbp]
    \centering
    \footnotesize
    \setlength{\tabcolsep}{2pt}
    \begin{tabular*}{\columnwidth}{@{\extracolsep{\fill}}lrrr@{}}
    \toprule
    \multicolumn{4}{@{}l}{\textbf{(a) Recovery after relabeling} ($n=75$)} \\
    \addlinespace[2pt]
    Intervention & New label A--C & New label D--J & Gap (pp) \\
    \midrule
    Swap labels only & 80.0\% & 46.3\% & 33.7 \\
    Swap option texts & 78.9\% & 46.3\% & 32.6 \\
    \midrule
    \end{tabular*}\par\nointerlineskip
    \begin{tabular*}{\columnwidth}{@{\extracolsep{\fill}}ccrrr@{}}
    \multicolumn{5}{@{}l}{\textbf{(b) Readout errors by shuffle location} ($n=486$)} \\
    \addlinespace[2pt]
    \multicolumn{2}{@{}c}{Setting (21 tokens each)} & \multicolumn{3}{c@{}}{Readout errors} \\
    \cmidrule(r){1-2}\cmidrule(l){3-5}
    CoT end & Answer suffix & Gold A--C & Gold D--J & Total \\
    \midrule
    \textit{Native} & \textit{Native} & 7.9\% & 24.0\% & 90 \\
    \textit{Shuffle} & \textit{Native} & 6.7\% & 24.3\% & 89 \\
    \textit{Native} & \textit{Shuffle} & 4.8\% & 5.3\% & 25 \\
    \bottomrule
    \end{tabular*}
    \caption{Hy4-Flash on MMLU-Pro. (a) We exclude swaps to the original prediction and average over the 75 of 77 D--J errors that allow swaps to both groups. (b) Rates are grouped by correct label.}
    \label{tab:hy4-local-retrieval}
\end{table}

These findings suggest a \emph{local--global conflict} at readout.
A local pattern can help predict what typically comes next yet favor the wrong continuation in a particular context.
For example, a model that often encounters three-option questions during training may learn to favor A, B or C after a familiar answer prompt.
The evidence for the answer to the question at hand lies earlier in the context.
In the cases we examine, the CoT explicitly states the correct option.
When the CoT points to a letter in D--J, a strong local preference for A--C may override the model's own conclusion.
This tension may explain the performance reversal.
On WikiText, shuffling disrupts local associations that help predict the next token.
On MMLU-Pro, weakening those associations may help Hy4-Flash follow the conclusion it has already reached.

\paragraph{Mitigating the conflict with adaptive gating.}
If local cues override earlier reasoning, weakening Engram when the model attends to distant tokens should reduce readout errors. We test this prediction with a gate that adjusts the weight of Engram's output at each token.
For Hy4-Flash, the gate sets this weight to the fraction of attention that each token assigns to itself and its two immediate predecessors.
For both Qwen models, we estimate the same fraction from the token mixing coefficients of the first recurrent layer.
The gate assigns the remaining weight to a replacement vector computed by substituting Gaussian samples for the retrieved embeddings before projection.
We rescale the mixture to preserve the original output norm (Appendix~\ref{app:adaptive-gating}).

\begin{figure*}[t]
\centering
\definecolor{engramCaseBlue}{HTML}{315E86}
\tcbset{engramcase/.style={colframe=engramCaseBlue,colback=engramCaseBlue!4!white,coltitle=white,fonttitle=\small\bfseries,fontupper=\small,boxrule=0.65pt,arc=2pt,boxsep=0pt,left=6pt,right=6pt,top=5pt,bottom=5pt,toptitle=3pt,bottomtitle=3pt,nobeforeafter,equal height group=engramcases,before upper={\raggedright}}}
\begin{minipage}[t]{\dimexpr(\textwidth-\columnsep)/2\relax}
\begin{tcolorbox}[engramcase,title={(a) Qwen4 \hfill MMLU-Pro \#182}]
\textbf{\textit{Native} and \textit{Shuffle} (46 tokens each)}\par
14 $\times$ 32.50 = 455.00\\
25\% of 237.40 = 59.35\\
Total = 514.35\par\medskip
\textbf{\textit{Off} (4,096 tokens)}\par
[\ldots] 455.00 + 59.35 = 514.35\par
Answer A) \$514.35.\par
Hmm, but there's a known problem: [\ldots]\par
{\footnotesize\ttfamily (\_1:r203hTrpkximsyDImakFxWELZ TbK} [\ldots]
\par\medskip
\textbf{Answer logits on the same \textit{Native} CoT}\par\smallskip
{\footnotesize
\begin{tabular*}{\linewidth}{@{\extracolsep{\fill}}lrrr@{}}
\toprule
Readout & I (\$59.35) & A (\$514.35) & A $-$ I \\
\midrule
\textit{Native} & 12.000 & \textbf{20.250} & $+8.250$ \\
\textit{Off} & \textbf{15.125} & 13.063 & $-2.063$ \\
\textit{Shuffle} & 14.750 & \textbf{18.125} & $+3.375$ \\
\textit{Mean Only} & 11.813 & \textbf{18.875} & $+7.063$ \\
\bottomrule
\end{tabular*}\par}
\end{tcolorbox}
\end{minipage}\hfill
\begin{minipage}[t]{\dimexpr(\textwidth-\columnsep)/2\relax}
\begin{tcolorbox}[engramcase,title={(b) Hy4-Flash \hfill MMLU-Pro \#5271}]
\textbf{\textit{Native} (307 tokens)}\par
[\ldots] 5 $-$ 4.78 + 0.36 = 0.22 + 0.36 = 0.58M. Option E 580,000. [\ldots]\par\smallskip
\textbf{\textit{Off} (150 tokens)}\par
[\ldots] 5.00 $-$ 4.78 + 0.36 = 0.22 +0.36=0.58m = \$580,000. Choice E. [\ldots]\par\smallskip
\textbf{\textit{Shuffle} (413 tokens)}\par
[\ldots] V\_L = 5.0m, V\_U = 4.78m, difference = 0.22m = 220k. Add 360k = 580k. Choice E. [\ldots]\par\medskip
\textbf{Answer logits on the same \textit{Native} CoT}\par\smallskip
{\footnotesize
\renewcommand{\arraystretch}{1.23}
\begin{tabular*}{\linewidth}{@{\extracolsep{\fill}}lrrr@{}}
\toprule
Readout & B (\$500k) & E (\$580k) & E $-$ B \\
\midrule
\textit{Native} & \textbf{16.500} & 16.000 & $-0.500$ \\
\textit{Off} & 16.125 & \textbf{17.500} & $+1.375$ \\
\textit{Shuffle} & 15.500 & \textbf{17.250} & $+1.750$ \\
\bottomrule
\end{tabular*}\par}
\end{tcolorbox}
\end{minipage}
\caption{CoT excerpts from two MMLU-Pro questions. All readout settings use the same \textit{Native} CoT for each question. A positive logit difference favors the correct option.}
\label{fig:engram-cases}
\end{figure*}

\begin{table}[!htbp]
    \centering
    \begingroup
    \footnotesize
    \setlength{\tabcolsep}{2.5pt}
    \begin{tabular*}{\columnwidth}{@{\extracolsep{\fill}}lrrr@{}}
    \toprule
    Model & MMLU-Pro & GPQA-Diamond & TriviaQA \\
    \midrule
    Qwen4    & $+0.30$ & $-2.53$ & $-0.10$ \\
    Qwen3.8  & $-0.40$ & $-3.03$ & $-0.10$ \\
    Hy4-Flash & $\mathbf{+7.30}$ & $0.00$ & $+1.44$ \\
    \bottomrule
    \end{tabular*}
    \endgroup
    \caption{Change in accuracy (percentage points) when replacing \textit{Native} readout with adaptive gating on the same \textit{Native} CoTs.}
    \label{tab:engram-adaptive-gate}
\end{table}

On fixed \textit{Native} CoTs, gating raises Hy4-Flash's MMLU-Pro accuracy by 7.3 percentage points over \textit{Native}, close to \textit{Off} but below \textit{Shuffle} (Tables~\ref{tab:engram-adaptive-gate} and~\ref{tab:confidence-intervals}).
Among CoTs that state the correct answer, nearly all the gains come from questions with correct labels in D--J. Unlike \textit{Off} and \textit{Shuffle}, it does not increase how often Hy4-Flash repeats incorrect conclusions (Table~\ref{tab:hy4-stated-readout}).
These results support the hypothesis that local cues can interfere with earlier reasoning.

\subsection{Case Studies}
\label{sec:case-studies}

In this section we provide some intuition on the two phenomenons we discovered.

\paragraph{A case of shared component dominance.}
On a sales commission problem (Figure~\ref{fig:engram-cases}a), Qwen4 generates identical CoTs under \textit{Native} and \textit{Shuffle}. Shuffling alters the behavior very little. Under \textit{Off}, it initially computes the correct total but then starts over and generates gibberish until the 4,096-token limit.
On the short CoT, \textit{Off} selects I (\$59.35), the commission alone. Restoring only the mean at readout recovers the correct total, A (\$514.35).

\paragraph{A possible local--global conflict.}
On a corporate finance problem (Figure~\ref{fig:engram-cases}b), Hy4-Flash correctly calculates a firm's tax shield as \$580,000 (E) in its CoT under \textit{Native}, \textit{Off}, and \textit{Shuffle}. \textit{Native} computes it twice, \textit{Off} solves for it directly, and \textit{Shuffle} also checks why the net benefit of \$220,000 (G) would be wrong. Of the nine combinations of generation and readout, only pairing the \textit{Native} CoT with \textit{Native} readout yields an error.
Although the \textit{Native} CoT explicitly names E, the logit for B exceeds that for E by 0.5 at \textit{Native} readout. Under \textit{Off}, the reversal comes mostly from raising the score of E. Under \textit{Shuffle}, E gains 1.25 and B loses 1.00. Both settings recover the answer the model had already computed. Note that shuffling drastically changed the format of the CoT, suggesting that the Engram of Hy4-Flash may carry some information about the reasoning pattern.

\section{Conclusion}
\label{sec:conclusion}

Engram improves factual recall in all four models, \textbf{yet its role in reasoning differs sharply across models.} Shuffling recovers nearly all the accuracy Qwen4 loses without Engram, suggesting that it relies on a component shared across Engram outputs. Hy4-Flash even benefits from shuffling on both reasoning benchmarks. On MMLU-Pro, local cues from Engram may override the answer it reached earlier.

A model can depend heavily on Engram while gaining little from retrieving the correct entry. Measuring how much accuracy drops when we disable Engram alone can obscure this distinction. To assess how well a model uses conditional memory in the future, it is also important to measure \textbf{how much it gains from matching each $n$-gram to the right entry.}

\section*{Limitations}

\paragraph{Evaluation scope.}
Generating and replaying long reasoning traces across Engram settings was costly, so our compute budget limited the number of benchmarks and questions we could evaluate. We chose multiple-choice reasoning tasks because our analysis requires comparing the logits of all answer labels at the same token position. Whether models tolerate shuffled Engram entries equally well when writing mathematical proofs or generating code remains an open question.

\paragraph{How does reliance on Engram emerge?}
Qwen4 relies much more heavily on Engram for reasoning than Qwen3.8 does, even though the two models use the same Engram design and have similarly strong shared components. In our small-scale pretraining experiment (Appendix~\ref{sec:training}), the model's reliance on the shared component continued to grow even after its share of the output energy had largely stabilized. It remains unclear how backbone architecture and training interact to produce the difference we observe between the two Qwen models.

\section*{Ethical Considerations}

Shuffling lookups at readout makes Hy4-Flash more likely to repeat incorrect conclusions (Table~\ref{tab:hy4-stated-readout}). We report agreement separately for correct and incorrect conclusions. We used AI assistants for literature searches, coding, data analysis, writing, and revision. We take full responsibility for this paper.

\section*{Acknowledgments}

We thank the teams who made the model weights and datasets used in this study publicly available.

\bibliography{anthology}

\clearpage
\appendix

\section{Additional Related Work}
\label{app:related-work}

\subsection{Model Architecture}
\label{app:model-architecture}

\paragraph{How a memory address is chosen.}
Product-key memory and subsequent memory layers use a learned query to select values from a table~\citep{lample2019product,berges2025memory}. \citet{roy2022ngrammer} form $n$-grams from discrete latent representations. Other designs derive the address directly from input tokens, making it possible to fetch features before the hidden state is available~\citep{huang2025overtokenized,yu2025scone,liu2026scaling}. Engram uses local tokens to choose the rows and the current hidden state to gate their contribution~\citep{cheng2026engram}. We can therefore change the address without changing the gate parameters.

\paragraph{Where memory enters the network.}
Qwen3.8-Flash-Next retrieves bigrams and trigrams at layer~2~\citep{qiu2026design,chen2026gaterq}. We observe the same placement and $n$-gram orders in Qwen4-35B-A3B. DeepSeek-V4.1-Flash also retrieves four-grams, places memory at layers~2 and~15, and omits the short convolution~\citep{deepseek2026v41flash,chen2026gaterq}. In the Hy4-Flash checkpoint, bigram and trigram lookups occur at layers~2, 12, 22 and~32. We number layers from one. Appendix~\ref{app:evaluation-protocols} lists the checkpoint IDs. The two Qwen models and Hy4-Flash each maintain four residual streams. As in Hyper-Connections and their manifold-constrained variant~\citep{zhu2025hyper,xie2025mhc}, parallel streams carry information between layers. We measure each stream separately because a shared lookup can produce different updates in different streams.

\subsection{What Does the Memory Contribute?}

\paragraph{Disabling memory.}
\citet{hu2026augmenting} found that removing a newly trained $n$-gram table largely undid gains on telecom questions while scores on MMLU and BIG-bench rose. In models pretrained with memory, \citet{chen2026gaterq} observed lower factual QA scores when they zeroed the tables in Qwen3.8-Flash-Next and DeepSeek-V4.1-Flash. In our experiments, \textit{Off} sets the final Engram update to zero in each residual stream. This removes the entire contribution, including any component shared across lookups.

\paragraph{Changing the lookup.}
In a transfer experiment from Llama~2 to Mistral, \citet{li2026frozen} found that permuting memory keys lowered mean performance on five QA tasks while reported perplexity was unchanged. In autoregressive image generation, \citet{wang2026engramvision} found that disabling memory severely hurt performance, yet changing which image of the same class supplied the hash inputs had little effect on next-token distributions. With the expert budget fixed, \citet{qiu2026design} found that expanding the $n$-gram vocabulary continued to lower training loss after some benchmark scores leveled off. We compare language modeling and QA while keeping each table with its original backbone.

\paragraph{Signals shared across inputs.}
\citet{sun2024massive} identified large activations whose values remain nearly constant across inputs and act as biases. Interventions that transfer hidden representations between contexts can reveal which information a model can use~\citep{ghandeharioun2024patchscopes}. We replace each memory update with a mean estimated on a separate corpus. This lets us compare the energy explained by a constant vector with the choices it restores (Section~\ref{sec:shared-components}).

\subsection{Reasoning and Answer Selection}

\paragraph{When to use memory.}
\citet[Appendix~G]{cheng2026engram} found that forcing the gate open improved factual recall but hurt reading comprehension relative to disabling memory. \citet{bi2026conditional} use features available before generation to route memory on scientific questions. Our intervention instead adjusts each token's memory contribution while the model rereads a fixed trace, using the weight assigned to nearby tokens.

\paragraph{Reading out an answer.}
For reasoning models, evaluation scores depend on the extraction rule~\citep{jo2025finding}. \citet{garcia2026last} showed that an explicit answer at the end of a trace can dominate the effect of corrupting intermediate steps. We hold the text fixed when comparing readout settings and examine label swaps separately (Appendix~\ref{app:label-swap}).

\section{Formalizations}
\label{app:formalizations}

\subsection{Convolution and Shared Energy}
\label{app:conv-shared-energy}

We analyze the convolution in Figure~\ref{fig:engram-stages}a before SiLU. For a random vector $X$, the population counterpart of the measure in Appendix~\ref{app:shared-components} is
\[
 S(X)=1-\frac{\mathbb{E}\|X-\mathbb{E}X\|^2}
                  {\mathbb{E}\|X\|^2}
     =\frac{\|\mathbb{E}X\|^2}{\mathbb{E}\|X\|^2}.
\]

\paragraph{Assumptions.}
Let $X_i$ be the normalized gated value in one channel at position $t-3i$, for $i=0,\ldots,3$. We consider positions with a full convolution window and assume that each $X_i$ has the same nonzero mean $\mu$ and finite variance $\sigma^2$. We allow correlations across positions. We assume a nonzero filter whose weights $k_i$ are all nonnegative or all nonpositive.

\paragraph{Effect within a channel.}
The output is $Y=\sum_i k_iX_i$. Since multiplying a channel by a nonzero scalar leaves its shared energy unchanged, we can divide $Y$ by $K=\sum_i k_i$. The result $Z=Y/K$ is a weighted average with weights $a_i=k_i/K\geq 0$ that sum to one. Hence $\mathbb{E}Z=\mu$. Expanding the square gives
\[
 \mathrm{Var}(Z)=\sigma^2-
 \sum_{i<j}a_i a_j\,\mathbb{E}[(X_i-X_j)^2].
\]
It follows that
\[
 S(Y)=\frac{\mu^2}{\mu^2+\mathrm{Var}(Z)}
 \geq \frac{\mu^2}{\mu^2+\sigma^2}=S(X_0).
\]
The increase is strict whenever two positions with nonzero weights differ with positive probability. Perfectly repeated inputs give equality. With equal weights and uncorrelated fluctuations, the variance falls to $\sigma^2/4$.

\paragraph{From channels to a residual stream.}
Each channel $c$ has its own filter. Write $K_c$ for the sum of its weights and $Z_c$ for its normalized output as above. Summing over channels gives
\[
 S(\mathbf{Y})=
 \frac{\sum_c K_c^2\mu_c^2}
      {\sum_c K_c^2(\mu_c^2+\mathrm{Var}(Z_c))}.
\]
If the assumptions hold in every channel and all $|K_c|$ are equal, the common factor cancels. Since $\mathrm{Var}(Z_c)\leq\sigma_c^2$ in every channel, the stream's shared energy cannot decrease. A strict decrease in variance in any channel suffices for a strict increase in shared energy.

When $|K_c|$ varies, the filter can also amplify some channels more than others. Giving greater weight to channels with little shared energy can reverse the result. The rise in Figure~\ref{fig:engram-stages}a is consistent with averaging across positions, but the figure alone cannot distinguish this effect from differences in amplification across channels.

\paragraph{Filter signs in the two Qwen models.}
We inspect the four weights of each depthwise filter before SiLU. In Qwen4, 1,023 of 8,192 filters (12.5\%) have weights of one sign, allowing zeros. In Qwen3.8, 2,078 of 10,240 (20.3\%) do. These filters account for 81.2\% and 35.5\% of $\sum_c K_c^2$, respectively. The sign condition therefore covers only a subset of channels, and their gains vary. The derivation describes one way shared energy can increase within a channel.

\subsection{Adaptive Gating at Readout}
\label{app:adaptive-gating}

\paragraph{Computing the gate.}
At each Engram layer, we use the weight assigned to the current token and its two immediate predecessors to estimate how strongly the model relies on local context.
Let $a_{thj}$ denote the weight that head $h$ at position $t$ assigns to position $j$ (Appendix~\ref{app:gating-implementation}).
We exclude the beginning-of-sequence token, number the remaining tokens from 1 and normalize each head's weights to sum to one.
We average the local weight across $H$ heads to obtain
\[
    \alpha_t = \frac{1}{H}\sum_{h=1}^{H}
        \sum_{j=\max(1,t-2)}^t a_{thj}.
\]
If a head has no weight left after exclusion, we set its contribution to one.

\paragraph{Mixing the outputs.}
For each residual stream, let $w_t$ be the original Engram output and $g_t$ the output obtained by replacing the retrieved embeddings with Gaussian samples before projection.
As more weight falls on distant tokens, $\alpha_t$ decreases and the gate gives less weight to $w_t$.
We rescale the mixture to preserve the original injection norm.
\[
\begin{aligned}
    v_t &= \alpha_t w_t+(1-\alpha_t)g_t,\\
    w'_t &= \frac{\lVert w_t\rVert_2}{\lVert v_t\rVert_2}v_t .
\end{aligned}
\]
If $v_t$ has zero norm, we retain $w_t$.

\section{Additional Results}
\label{app:additional-results}

\begin{figure*}[!t]
    \centering
    \includegraphics[width=\linewidth]{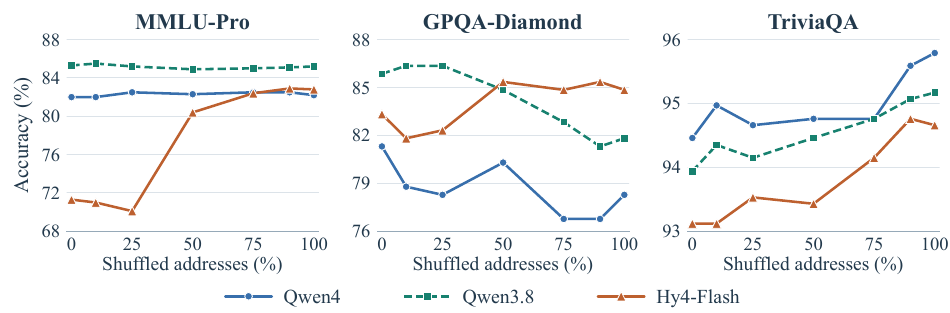}
    \caption{Readout accuracy on fixed \textit{Native} CoTs as we remap more addresses. Markers show the seven tested rates (0, 10, 25, 50, 75, 90 and 100\%). Each panel has its own vertical scale. TriviaQA uses four candidates.}
    \label{fig:shuffle-rate}
\end{figure*}

\subsection{Confidence Intervals}
\label{app:confidence-intervals}

We report pointwise 95\% percentile intervals for paired score differences (10,000 bootstrap draws). Within each benchmark, we resample questions with replacement, keeping all matched outcomes together. On free-response TriviaQA, we draw 974 question IDs and retain all responses for each sampled ID. For each reasoning average, we give all six model--benchmark pairs equal weight in every draw. The pilot-excluded analysis resamples only the remaining 936 questions. Intervals condition on the saved runs and do not account for selection bias or multiple comparisons.

\begin{table}[!htbp]
\centering
\footnotesize
\setlength{\tabcolsep}{2.0pt}
\begin{tabular*}{\columnwidth}{@{\extracolsep{\fill}}llrr@{}}
\toprule
Model & Benchmark & $\Delta$ & 95\% CI \\
\midrule
\multicolumn{4}{@{}l}{\textit{Native} $-$ \textit{Off}, free-response EM (Table~\ref{tab:engram-on-off})} \\
Qwen4 & TriviaQA & $+49.70$ & $[46.48,52.92]$ \\
Qwen3.8 & TriviaQA & $+12.60$ & $[9.80,15.42]$ \\
DeepSeek & TriviaQA & $+13.70$ & $[11.12,16.29]$ \\
Hy4-Flash & TriviaQA & $+15.30$ & $[12.66,18.07]$ \\
\midrule
\multicolumn{4}{@{}l}{\textit{Shuffle} $-$ \textit{Native}, both stages (Table~\ref{tab:engram-generation-readout})} \\
Qwen4 & MMLU-Pro & $-3.80$ & $[-6.10,-1.60]$ \\
Qwen3.8 & MMLU-Pro & $-1.40$ & $[-3.10,0.30]$ \\
Hy4-Flash & MMLU-Pro & $+9.70$ & $[7.00,12.40]$ \\
Qwen4 & GPQA & $-3.03$ & $[-8.59,2.53]$ \\
Qwen3.8 & GPQA & $-5.05$ & $[-9.60,-0.51]$ \\
Hy4-Flash & GPQA & $+6.06$ & $[1.01,11.11]$ \\
\multicolumn{2}{@{}l}{All six pairs} & $+0.41$ & $[-1.22,2.03]$ \\
\midrule
\multicolumn{4}{@{}l}{\textit{Shuffle} $-$ \textit{Off}, both stages (Table~\ref{tab:engram-generation-readout})} \\
Qwen4 & MMLU-Pro & $+44.50$ & $[40.90,47.90]$ \\
Qwen4 & GPQA & $+43.94$ & $[35.86,52.02]$ \\
\multicolumn{2}{@{}l}{All six pairs} & $+16.42$ & $[14.46,18.28]$ \\
\midrule
\multicolumn{4}{@{}l}{\textit{Mean Only} $-$ \textit{Native}, readout (Table~\ref{tab:mean-ablation})} \\
Qwen4 & MMLU-Pro & $-0.90$ & $[-1.90,0.00]$ \\
Qwen3.8 & MMLU-Pro & $0.00$ & $[-0.70,0.70]$ \\
Hy4-Flash & MMLU-Pro & $+0.30$ & $[-2.60,3.30]$ \\
Qwen4 & GPQA & $+2.02$ & $[-1.01,5.05]$ \\
Qwen3.8 & GPQA & $-1.01$ & $[-3.54,1.52]$ \\
Hy4-Flash & GPQA & $-6.57$ & $[-12.12,-1.01]$ \\
\midrule
\multicolumn{4}{@{}l}{Hy4-Flash readout $-$ \textit{Native} on MMLU-Pro} \\
\multicolumn{2}{@{}l}{\textit{Shuffle}, no CoT} & $-6.60$ & $[-9.40,-3.80]$ \\
\multicolumn{2}{@{}l}{\textit{Shuffle}, fixed \textit{Native} CoT} & $+11.50$ & $[9.40,13.70]$ \\
\multicolumn{2}{@{}l}{Gated, fixed \textit{Native} CoT} & $+7.30$ & $[5.30,9.40]$ \\
\multicolumn{2}{@{}l}{Gated, outside pilot} & $+6.84$ & $[4.70,8.97]$ \\
\midrule
\multicolumn{4}{@{}l}{Hy4-Flash, fixed \textit{Native} CoT on MMLU-Pro} \\
\multicolumn{2}{@{}l}{Gated $-$ \textit{Off}} & $-0.10$ & $[-1.80,1.60]$ \\
\multicolumn{2}{@{}l}{Gated $-$ \textit{Shuffle}} & $-4.20$ & $[-5.70,-2.70]$ \\
\bottomrule
\end{tabular*}
\caption{Paired changes in exact match or accuracy (percentage points). We use 1,000 MMLU-Pro questions (936 outside the pilot) and all 198 GPQA-Diamond questions (GPQA) in a single option order. Readout comparisons use the same text in both conditions.}
\label{tab:confidence-intervals}
\end{table}

In Table~\ref{tab:engram-generation-readout}, let $S$, $O$ and $N$ be the diagonal scores for \textit{Shuffle}, \textit{Off} and \textit{Native}. For Qwen4, $(S-O)/(N-O)$ gives 92.1\% recovery on MMLU-Pro and 93.5\% on GPQA-Diamond.

The interval for the mean difference between \textit{Shuffle} and \textit{Native} includes zero (Table~\ref{tab:confidence-intervals}). It does not establish equivalence. For Hy4-Flash on MMLU-Pro, providing the \textit{Native} CoT changes the effect of shuffling at readout by $+18.10$ points ($[14.60,21.60]$). Shuffling only during generation changes accuracy by $-3.00$ points ($[-6.10,0.10]$) relative to \textit{Native} at both stages.

\subsection{Varying the Shuffling Rate}
\label{app:shuffle-rates}

We hold each model's \textit{Native} CoTs fixed and vary the fraction of addresses remapped at readout (Appendix~\ref{app:engram-shuffle}).
For Hy4-Flash, accuracy falls from 71.3\% to 70.1\% at 25\% shuffling, then rises to 80.4\% at 50\% and 82.8\% at 100\% (Figure~\ref{fig:shuffle-rate}).
On the same task, both Qwen models stay within 0.5 percentage points of their respective \textit{Native} scores throughout.
On GPQA-Diamond, both Qwen models lose accuracy at full shuffling. On TriviaQA, all three models gain slightly when we shuffle only at readout.

\subsection{Interventions on Shared Components}
\label{app:accuracy-recovery}

\paragraph{Keeping the mean.}
Table~\ref{tab:mean-ablation} gives the accuracies behind Figure~\ref{fig:shared-components}. The hatched bars in the right panel show \textit{Remove Mean}, discussed below. On GPQA-Diamond, Qwen3.8 loses nine correct answers under \textit{Off} and regains seven with \textit{Mean Only}. For Qwen4 on GPQA-Diamond and Hy4-Flash on TriviaQA, the losses are just two and three answers, respectively. In both cases, \textit{Mean Only} exceeds \textit{Native}. On GPQA-Diamond, however, Hy4-Flash loses 6.57 points under \textit{Mean Only} even though \textit{Off} improves its score.

\begin{table}[!htbp]
    \centering
    \small
    \setlength{\tabcolsep}{2pt}
    \begin{tabular*}{\columnwidth}{@{\extracolsep{\fill}}lrrrr@{}}
    \toprule
    Model & \textit{Native} & \textit{Off} & \shortstack{Mean\\Only} & \shortstack{Remove\\Mean} \\
    \midrule
    \multicolumn{5}{@{}l}{\textit{MMLU-Pro}} \\
    Qwen4 & 81.90 & 72.40 & 81.00 & 39.50 \\
    Qwen3.8 & 85.20 & 85.40 & 85.20 & 85.40 \\
    Hy4-Flash & 71.30 & 78.70 & 71.60 & 81.60 \\
    \midrule
    \multicolumn{5}{@{}l}{\textit{GPQA-Diamond}} \\
    Qwen4 & 80.30 & 79.29 & 82.32 & 34.34 \\
    Qwen3.8 & 85.35 & 80.81 & 84.34 & 83.84 \\
    Hy4-Flash & 83.33 & 84.85 & 76.77 & 84.85 \\
    \midrule
    \multicolumn{5}{@{}l}{\textit{TriviaQA}} \\
    Qwen4 & 94.25 & 95.48 & 95.28 & 95.07 \\
    Qwen3.8 & 93.94 & 94.76 & 94.66 & 93.94 \\
    Hy4-Flash & 93.12 & 92.81 & 96.51 & 93.22 \\
    \bottomrule
    \end{tabular*}
    \caption{Accuracy (\%) on fixed \textit{Native} CoTs. The four settings inject $w_t$, $0$, $\mu$ and $w_t-\mu$, respectively. We use the baselines from the same run as the interventions (Appendix~\ref{app:shared-interventions}).}
    \label{tab:mean-ablation}
\end{table}

\paragraph{Removing the mean.}
On MMLU-Pro, the three models remain within one point of \textit{Native} when given only the mean. Subtracting it from each output reveals a sharp difference. Qwen4 loses 42.4 points, Qwen3.8 gains 0.2 and Hy4-Flash gains 10.3. Thus, similar accuracy with the mean alone can coexist with very different responses to its removal. Subtraction changes both the direction and the norm of the update.

\paragraph{Replacing one stream per layer.}
Of the MMLU-Pro answers that Hy4-Flash changes in Table~\ref{tab:stream-replacement}, 37 change from wrong to correct, 51 from correct to wrong and 47 from one wrong option to another.
We compare correctness before and after replacement using two-sided exact McNemar tests. Across the nine model--benchmark pairs, the smallest $p$-value is 0.013 for Qwen3.8 on TriviaQA (12 gains and two losses), or 0.116 after Holm correction. These tests cover one noise seed and do not establish equivalence.

\subsection{Readout with and without a CoT}
\label{app:cot-endpoints}

We compare the same questions and answer prompts with either no reasoning tokens or up to 4,096 tokens from each model's \textit{Native} CoT (Table~\ref{tab:cot-endpoints}).
On MMLU-Pro, shuffling lowers Hy4-Flash's accuracy by 6.6 points without a CoT and raises it by 11.5 points with a CoT. Qwen4 gains 10.4 points without a CoT and only 0.2 with one.
On TriviaQA, shuffling hurts all three models without a CoT but helps all three with a fixed \textit{Native} CoT.

\begin{table}[!htbp]
    \centering
    \footnotesize
    \setlength{\tabcolsep}{1.5pt}
    \begin{tabular*}{\columnwidth}{@{\extracolsep{\fill}}lrrrrrr@{}}
    \toprule
    & \multicolumn{3}{c}{No CoT} & \multicolumn{3}{c}{\textit{Native} CoT} \\
    \cmidrule(lr){2-4}\cmidrule(l){5-7}
    Model & \textit{Native} & \textit{Off} & \textit{Shuffle} & \textit{Native} & \textit{Off} & \textit{Shuffle} \\
    \midrule
    \multicolumn{7}{@{}l}{\textit{MMLU-Pro}} \\
    Qwen4 & 38.60 & 19.00 & 49.00 & 82.00 & 72.20 & 82.20 \\
    Qwen3.8 & 62.30 & 62.00 & 61.50 & 85.30 & 85.50 & 85.20 \\
    Hy4-Flash & 56.00 & 57.20 & 49.40 & 71.30 & 78.70 & 82.80 \\
    \midrule
    \multicolumn{7}{@{}l}{\textit{GPQA-Diamond}} \\
    Qwen4 & 37.88 & 28.28 & 40.40 & 81.31 & 79.29 & 78.28 \\
    Qwen3.8 & 46.97 & 44.44 & 43.43 & 85.86 & 81.82 & 81.82 \\
    Hy4-Flash & 40.40 & 42.42 & 45.45 & 83.33 & 84.85 & 84.85 \\
    \midrule
    \multicolumn{7}{@{}l}{\textit{TriviaQA}} \\
    Qwen4 & 94.76 & 72.38 & 86.96 & 94.46 & 94.97 & 95.79 \\
    Qwen3.8 & 96.30 & 94.76 & 94.15 & 93.94 & 94.76 & 95.17 \\
    Hy4-Flash & 97.64 & 92.81 & 92.92 & 93.12 & 92.81 & 94.66 \\
    \bottomrule
    \end{tabular*}
    \caption{Readout accuracy (\%) on 1,000 MMLU-Pro, 198 GPQA-Diamond and 974 four-candidate TriviaQA questions. We vary the readout setting on identical prompts, first without a CoT and then with a fixed \textit{Native} CoT of up to 4,096 tokens.}
    \label{tab:cot-endpoints}
\end{table}

\paragraph{Option order.}
Table~\ref{tab:cot-endpoints} uses the same GPQA-Diamond option order as Table~\ref{tab:engram-generation-readout}. Averaging the no-CoT results over four orders changes the sign of the effect for Hy4-Flash. Its \textit{Native} and \textit{Shuffle} scores are then 44.32\% and 43.18\%, respectively.

\subsection{Additional Checks on Answer Readout}
\label{app:stated-answers}

\paragraph{Across models.}
We apply the rule in Appendix~\ref{app:answer-readout} to both reasoning benchmarks. On MMLU-Pro, we identify six Qwen4 traces and 287 Qwen3.8 traces that explicitly state the correct option. Both models select that option in every case under all four readout settings. Table~\ref{tab:engram-stated-answers} gives the corresponding results on GPQA-Diamond.

\begin{table}[htbp]
    \centering
    \begingroup
    \footnotesize
    \setlength{\tabcolsep}{2pt}
    \begin{tabular*}{\columnwidth}{@{\extracolsep{\fill}}lrrrrr@{}}
    \toprule
    Model & $n$ & \textit{Native} & \textit{Off} & \textit{Shuffle} & Gated \\
    \midrule
    Qwen4 & 4 & 0 & 0 & 1 & 1 \\
    Qwen3.8 & 30 & 0 & 0 & 0 & 0 \\
    Hy4-Flash & 57 & 4 & 2 & 1 & 3 \\
    \bottomrule
    \end{tabular*}
    \endgroup
    \caption{Readout errors on GPQA-Diamond among the $n$ \textit{Native} CoTs that state the correct option.}
    \label{tab:engram-stated-answers}
\end{table}

\paragraph{Sensitivity to phrasing.}
The small sample for Qwen4 may reflect how it phrases its conclusions. When the standard pattern is absent, we also accept a choice at the end of the trace, such as \texttt{Answer F.} or \texttt{The answer is F.}
On MMLU-Pro, this raises the number of correctly stated answers to 547 for Qwen4, 314 for Qwen3.8 and 487 for Hy4-Flash. The number of \textit{Native} readout errors stays unchanged for all three models.

\paragraph{Which answers change?}
For Hy4-Flash on MMLU-Pro, the extraction rule leaves 473 of 1,000 traces unclassified. It identifies 486 correct and 41 incorrect conclusions. Among traces that state the correct option, \textit{Off} makes 31 readout errors. Relative to \textit{Native}, \textit{Shuffle} corrects 78 errors and introduces three. The gate corrects 60 and introduces 14.

\paragraph{Ties between options.}
In the readout comparison, ties go to the candidate with the lowest first-token ID. Excluding cases with a tie for the highest score under either \textit{Native} or \textit{Shuffle} leaves 461 of the 486 correctly concluded Hy4-Flash traces. \textit{Native} still makes 72 errors, including 67 choices of A--C. \textit{Shuffle} makes 12.

\paragraph{Excluding pilot questions.}
On the 936 MMLU-Pro questions outside the pilot (Appendix~\ref{app:gating-implementation}), Hy4-Flash answers 675 correctly under \textit{Native}, 741 under \textit{Off}, 778 under \textit{Shuffle} and 739 with adaptive gating. The gate gains 6.84 percentage points over \textit{Native} on this subset and trails \textit{Off} by two questions.

\subsection{Disentangling Gate and Value Lookups}
\label{app:gate-value}

Which lookup accounts for Hy4-Flash's gain at readout? In each of its four Engram layers, we independently choose the address for the key used to compute the gate and the address for the value. With $i,j\in\{\textit{Native},\textit{Shuffle}\}$, the update is
\[
    w_t^{i,j}= g_t^{i} v_t^{j} + b\odot v_t^{j}.
\]
Here $g_t^i$ is the model's own gate, computed from the current hidden state and the key retrieved under setting $i$. The learned scale $b$ stays fixed. We recompute the gate at each layer and use no additional adaptive gate.

\begin{table}[!htbp]
    \centering
    \small
    \setlength{\tabcolsep}{2pt}
    \begin{tabular*}{\columnwidth}{@{\extracolsep{\fill}}llrrr@{}}
    \toprule
    Gate key & Value & \shortstack{MMLU-\\Pro} & \shortstack{GPQA-\\Diamond} & NLL \\
    \midrule
    Native & Native & 71.3 & 83.33 & 2.865 \\
    Native & Shuffle & 83.5 & 84.85 & 3.419 \\
    Shuffle & Native & 69.5 & 81.82 & 2.912 \\
    Shuffle & Shuffle & 82.8 & 84.85 & 3.612 \\
    \bottomrule
    \end{tabular*}
    \caption{Hy4-Flash readout accuracy (\%) on MMLU-Pro and GPQA-Diamond with fixed \textit{Native} CoTs, and WikiText NLL (nats/token).}
    \label{tab:gate-value}
\end{table}

On MMLU-Pro, shuffling the value lookup alone raises accuracy by 12.2 points, while shuffling only the gate's key lowers it by 1.8 points (Table~\ref{tab:gate-value}). Of the 125 errors that full shuffling corrects, 117 are also corrected by shuffling the value alone.
The same intervention increases WikiText NLL by 0.554 nats per token. The reversal between language modeling and answer readout thus persists with the original key lookup.

\subsection{Pretraining a Small Model with Engram}
\label{sec:training}

\begin{figure*}[t]
    \centering
    \IfFileExists{figures/training-dynamics.pdf}{%
        \includegraphics[width=\linewidth]{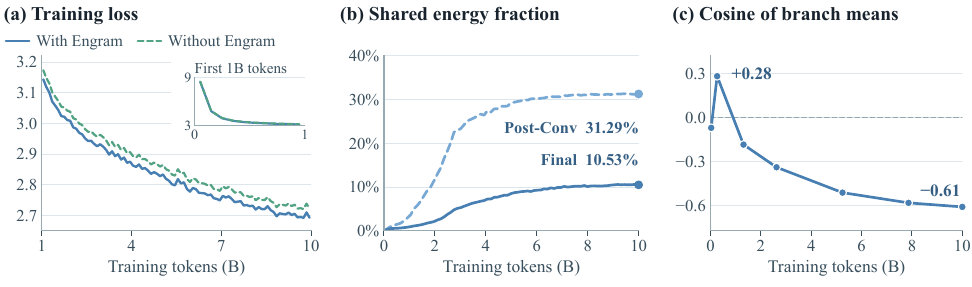}%
    }{%
        \fbox{\texttt{figures/training-dynamics.pdf}}%
    }
    \caption{(a) Training loss per 100M tokens with the first 1B in the inset. (b) Shared energy in the convolutional output after SiLU (\textbf{Post-Conv}) and in the sum of both branches (\textbf{Final}), averaged equally across streams. (c) Cosine similarity between the two branch means. Negative values indicate partial cancellation.}
    \label{fig:training-dynamics}
\end{figure*}

\subsubsection{Training Setup}
\label{sec:training-config}

We study whether a strong shared component and partial cancellation, observed in different pretrained models in Section~\ref{sec:shared-mechanisms}, can develop together in a single model.

We train two 300M-parameter Transformers with identical initial backbone weights on the same 10B tokens in the same order. We add a 100M-parameter Engram to one model at layer 2. As in both Qwen models, Engram sums the outputs of a direct branch and a convolutional branch. Appendix~\ref{app:small-engram-training} gives the training and measurement details.

\subsubsection{Shared Components and Cancellation}
\label{sec:emerging-shared-components}

The Engram model maintains a small advantage in training loss after the first billion tokens (Figure~\ref{fig:training-dynamics}a).

In both pretrained Qwen models, shared energy rises sharply during convolution (Figure~\ref{fig:engram-stages}a). To see when this shared component emerges in our model, we track shared energy in the convolutional branch and in the final Engram output. Both continue to grow after the loss gap stabilizes, with a much steeper rise in the convolutional branch (Figure~\ref{fig:training-dynamics}b).

In the deeper Engram layers of Hy4-Flash, the means of the gated and scaled terms point in nearly opposite directions (Figure~\ref{fig:engram-stages}b). To test whether similar cancellation occurs in our model, we measure the cosine similarity between the mean outputs of the direct and convolutional branches. After an initial rise, the cosine turns negative and continues to fall (Figure~\ref{fig:training-dynamics}c). By the end of training, the means partly cancel in every stream. Weakening this cancellation while holding the output norm fixed hurts next-token prediction (Appendix~\ref{app:branch-perturbations}).

Thus, a shared component can grow during pretraining even as the two branches increasingly offset each other.

\subsubsection{Reliance on the Convolutional Mean}
\label{app:training-reliance}

Does the model come to rely on the shared component as soon as it emerges? At each checkpoint, we estimate the mean $\mu_C$ of the convolutional output $C_t$ after SiLU separately for each stream. We either subtract $\mu_C$ from $C_t$ or replace $C_t$ with $\mu_C$, leaving the direct branch intact. We use the same calibration and evaluation tokens as in Figure~\ref{fig:training-dynamics}b.

\begin{table}[!htbp]
    \centering
    \small
    \setlength{\tabcolsep}{3pt}
    \begin{tabular*}{\columnwidth}{@{\extracolsep{\fill}}rrrrr@{}}
    \toprule
    & & & \multicolumn{2}{c}{$\Delta$NLL} \\
    \cmidrule(l){4-5}
    Step & $S_C$ (\%) & NLL & $C_t-\mu_C$ & $\mu_C$ \\
    \midrule
    1,000 & 1.00 & 3.782 & $-0.00002$ & $+0.002$ \\
    10,000 & 20.15 & 2.847 & $+0.008$ & $+0.007$ \\
    20,000 & 29.58 & 2.718 & $+0.299$ & $+0.022$ \\
    30,000 & 31.10 & 2.641 & $+0.989$ & $+0.041$ \\
    38,147 & 31.29 & 2.606 & $+1.122$ & $+0.052$ \\
    \bottomrule
    \end{tabular*}
    \caption{Shared energy $S_C$ averaged equally across streams, \textit{Native} validation NLL (nats/token) and its change when we remove or keep only the convolutional mean. Each row uses the mean and baseline from that checkpoint.}
    \label{tab:training-reliance}
\end{table}

From step 20,000 to the end of training, shared energy in the convolutional branch rises from 29.58\% to 31.29\%, while the cost of removing its mean rises from 0.299 to 1.122 nats per token (Table~\ref{tab:training-reliance}). Keeping only the mean costs 0.052 at the final step. In this model, reliance on the shared component continues to grow after its share of the output energy has largely stabilized.

\subsubsection{Does Cancellation Help Prediction?}
\label{app:branch-perturbations}

At the final checkpoint, we change how strongly the convolutional branch offsets the direct branch. We keep the length of the final Engram vector fixed at each token in each stream.

\paragraph{Direction of the perturbation.}
Within each stream, let $u$ be the direct branch mean and write the convolutional mean as $p+r$, where $p$ is its projection onto $u$. In all four streams, $p$ points opposite to $u$. To weaken cancellation, we subtract $\min(\|p\|,\|r\|)\,p/\|p\|$ from the final Engram vector and restore its original norm. For the other conditions, we rotate the original vector through the same angle toward $p$ to strengthen cancellation, toward $-r$ for the orthogonal control, or toward a fixed Gaussian direction orthogonal to $u$ for the random control.

\paragraph{Weakening cancellation hurts prediction.}
Weakening cancellation raises loss more than strengthening it on all 32 sequences (Table~\ref{tab:branch-perturbations}). The mean difference is 0.595 nats per token (paired bootstrap 95\% CI $[0.456, 0.744]$, 10,000 resamples). Both controls change loss by less than 0.004. This asymmetry suggests that the model relies on the convolutional branch to offset part of the direct branch mean.

\begin{table}[!htbp]
    \centering
    \small
    \begin{tabular}{@{}lrr@{}}
        \toprule
        Intervention & NLL & $\Delta$NLL \\
        \midrule
        \textit{Native} & 2.9254 & --- \\
        Weaken cancellation & 3.5285 & $\mathbf{+0.6031}$ \\
        Strengthen cancellation & 2.9332 & $+0.0078$ \\
        Orthogonal & 2.9290 & $+0.0036$ \\
        Random & 2.9292 & $+0.0038$ \\
        \bottomrule
    \end{tabular}
    \caption{Next-token NLL (nats/token) on the first 1,024 tokens of 32 held-out sequences. $\Delta$NLL is relative to \textit{Native}.}
    \label{tab:branch-perturbations}
\end{table}

\section{Implementation Details}
\label{app:implementation-details}

\subsection{Evaluation with and without Engram}
\label{app:evaluation-protocols}

\paragraph{Paired inference.}
For Table~\ref{tab:engram-on-off}, we fix the prompt, sampling parameters and random seed for each model and input. The Engram setting applies from the first prompt token through the final answer. We use the following checkpoints.
\begin{quote}\small\raggedright
\nolinkurl{Qwen/Qwen3.8-Flash-Next}\\
\nolinkurl{Qwen/Qwen4-35B-A3B}\\
\nolinkurl{deepseek-ai/DeepSeek-V4.1-Flash-1017}\\
\nolinkurl{tencent/Hy4-flash}
\end{quote}

\paragraph{Sampling.}
Both Qwen models use temperature 1.0, top-$p$ of 0.95, top-$k$ of 20 and \texttt{xhigh} reasoning effort. DeepSeek and Hy4-Flash use temperatures of 1.0 and 0.9, respectively, with \texttt{high} reasoning effort and no top-$k$ or top-$p$ filtering.

\paragraph{TriviaQA.}
We draw 1,000 rows without replacement from the \texttt{rc.nocontext} validation split (974 question IDs). Reasoning and the answer share 4,160 tokens. After the first end-of-reasoning marker, we extract the last \texttt{Final answer} field and compare it with all accepted aliases after normalization. Missing, empty or overlong answers (over 512 characters) count as incorrect. All responses enter both averages. For Qwen4, only 309 responses are parseable under \textit{Off} (482 missing markers, 106 missing fields and 103 overlong answers), compared with 917 under \textit{Native}.

\paragraph{MMLU-Pro and GPQA-Diamond.}
We draw 2,000 of the 12,032 MMLU-Pro test rows without replacement using Python's \texttt{random.Random(20261127)}, sort by source index and keep the first 1,000 (maximum zero-based index 5,976). We reuse these questions in their original option order. For all 198 GPQA-Diamond questions, we average scores and lengths over four sampled orders per question (repeats allowed). On both tasks, we retain up to 4,096 reasoning tokens, measure the retained length, append the end-of-reasoning marker and a fixed prompt, and select the most probable valid letter.

\subsection{Shuffling and Answer Scoring}
\label{app:engram-shuffle}

\paragraph{Table lookup.}
For each hash head, we draw a single permutation. For a table with $m$ rows, we map each valid row index $j$ to $(aj+b)\bmod m$, with $a$ coprime to $m$. Two $n$-grams that originally shared a row still share one after shuffling. We use the same mapping across questions.

\paragraph{Partial shuffling.}
For Figure~\ref{fig:shuffle-rate}, we assign each (layer, hash head, row) tuple a fixed pseudorandom number in $[0,1)$ using the same seed. At rate $p$, we apply the full permutation to rows whose number is below $p$ and leave the rest unchanged. Increasing $p$ therefore expands the selected set. At intermediate rates the resulting mapping can send distinct rows to the same destination.

\paragraph{Scoring in Sections~\ref{sec:necessary} and~\ref{sec:components}.}
We use the same MMLU-Pro questions and a single option order for GPQA-Diamond. Figure~\ref{fig:shuffle-accuracy} compares the diagonal entries of Table~\ref{tab:engram-generation-readout}, with each setting applied throughout prompt processing, decoding and readout. Rescoring saved traces can yield slightly different baselines from Table~\ref{tab:engram-on-off} (e.g., 82.0\% vs.\ 82.3\% for Qwen4 on MMLU-Pro). We compare settings within each run.

\paragraph{Four-candidate TriviaQA.}
We keep one example per ID and up to 4,096 reasoning tokens. We rank four strings by mean log probability per token without listing them in the prompt. We reuse manually chosen candidates for 64 questions. For the other 910, we draw three distractors from other answers in the pool, favoring similar answer types and lengths and shared question terms. We exclude overlapping aliases and require distinct initial tokens for each model. All models score the same candidates. This ranking task differs from free-response exact match in Table~\ref{tab:engram-on-off}.

\paragraph{Reusing a CoT.}
For each readout in Section~\ref{sec:components}, we recompute the hidden states for the entire input under the chosen setting. By default, the intervention starts at the first token of the question, even when the CoT text is fixed. Appendix~\ref{app:label-swap} describes the two position-specific interventions.

\subsection{Shared Components and Injection Strength}
\label{app:shared-components}

\paragraph{Shared energy.}
We reconstruct the outputs of the three pretrained models on CPU under \textit{Native} using the same 32 WikiText passages. We split the passages into two groups of 16. Let $i$ index one of the four residual streams in a particular module and let $x_{it}$ be the vector added to it at token $t$. We estimate $\mu_{i,-t}$ from all tokens in the group that does not contain $t$. Summing over valid tokens in both groups gives
\[
    E_i=\sum_t\lVert x_{it}\rVert_2^2,\quad
    S_i=1-\frac{\sum_t\lVert x_{it}-\mu_{i,-t}\rVert_2^2}{E_i}.
\]
The backbone score includes all streams in all attention and feed-forward sublayers.

\paragraph{Injection strength.}
Let $h_{st}$ denote the state of stream $s$ immediately before Engram adds $w_{st}$ at token $t$. For each layer, we divide the root mean square of the added vectors by that of the incoming states, pooling tokens and streams,
\[
    \sqrt{\frac{\sum_{s,t}\lVert w_{st}\rVert_2^2}
               {\sum_{s,t}\lVert h_{st}\rVert_2^2}}.
\]
Computing the ratio separately at each layer prevents large residual norms in deeper layers from dominating the comparison.

\subsection{Interventions and Memory Measurements}
\label{app:shared-interventions}

\paragraph{Mean interventions.}
We estimate a separate mean $\mu$ for each Engram layer and stream over all tokens in 64 WikiText passages under \textit{Native}. At readout we replace $w_t$ with $\mu$ for \textit{Mean Only} and with $w_t-\mu$ for \textit{Remove Mean}. We apply no rescaling or noise. We score answers as in Appendix~\ref{app:engram-shuffle} and use baselines from the same run as the interventions. For the Qwen models, these baselines differ slightly from the independent runs in Table~\ref{tab:engram-generation-readout}.

\paragraph{Memory measurements.}
\label{app:readout-cost}
In the \textit{Mean Only} configuration of Table~\ref{tab:readout-cost}, we replace the Engram module with one precomputed mean per residual stream. We run each configuration in a separate vLLM process with BF16 weights, four-way tensor parallelism on RTX PRO 6000 GPUs, a fixed 2\,GiB cache per GPU and no prefix caching. After warm-up, we measure the memory allocated to tensors on each GPU while idle and report the maximum across devices. We obtain the same values after replaying 1,000 MMLU-Pro questions with their saved \textit{Native} CoTs one at a time. For CPU offloading, we sum the bytes occupied by the pinned table weights across all four workers.

\paragraph{Replacing one stream per layer.}
For Table~\ref{tab:stream-replacement}, we select the stream with the lowest $S_i$ in each Engram layer using the split in Appendix~\ref{app:shared-components}. We select stream 2 in both Qwen models, with $S_i$ of 6.42\% for Qwen4 and 4.30\% for Qwen3.8. For Hy4-Flash we intervene simultaneously on stream 1 in layer 2 and stream 4 in layers 12, 22 and 32.
We estimate the mean and variance of each output coordinate on the calibration passages used for the mean interventions. At each valid token, we draw each coordinate independently from the corresponding Gaussian. We leave the other three streams untouched at that layer. The noise is fixed across candidate answers for the same question.
We recompute the \textit{Native} baseline for both Qwen models and reuse the saved \textit{Native} scores for Hy4-Flash.

\subsection{WikiText Loss and Answer Extraction}
\label{app:answer-readout}

\paragraph{WikiText.}
We average next-token negative log-likelihood first within each of 192 passages and then across passages. These passages are disjoint from those used for the mean interventions in Appendix~\ref{app:shared-interventions}.

\paragraph{Identifying explicit answers.}
We consider \textit{Native} CoTs that end before the token limit. In the last 256 tokens we look for \texttt{final answer is:} followed by a valid option letter, optionally preceded by an opening parenthesis.
We require all matches to agree and reject a trace if a different standalone letter from A to J follows the last match.
Traces that fail these checks remain unclassified.

\subsection{Label Swaps and Shuffle Location}
\label{app:label-swap}

\paragraph{Selecting questions.}
Among the 486 Hy4-Flash CoTs that explicitly state the correct option on MMLU-Pro, \textit{Native} readout fails on 90. Of these, 77 have a correct label in D--J. We test each possible swap of the correct option with a distractor under \textit{Native} readout. We exclude the originally predicted letter as a target so that repeating the original prediction cannot count as recovery. Two four-option questions have no other target in D--J, leaving 75 questions for the paired comparison in Table~\ref{tab:hy4-local-retrieval}a.

\paragraph{Two ways to relabel an option.}
On MMLU-Pro question \#89, the correct label is D and the model originally chose C. Consider moving the correct answer to A. Let $x_A$ and $x_D$ denote the original option texts. The first and fourth positions then read
\begin{center}
\small
\begin{tabular}{@{}lll@{}}
    \toprule
    Condition & First & Fourth \\
    \midrule
    Original & A. $x_A$ & D. $x_D$ \\
    Swap labels only & D. $x_A$ & A. $x_D$ \\
    Swap option texts & A. $x_D$ & D. $x_A$ \\
    \bottomrule
\end{tabular}
\end{center}
In both versions we exchange references to options A and D in the same saved CoT, including the stated answer. We annotate references in context so that variables, units and other uses of the letters remain intact. We keep the question stem and answer suffix fixed and do not regenerate the CoT.

\paragraph{Recovery.}
For each question, we compute the fraction of swaps for which the model selects the new correct letter, separately for targets in A--C and D--J. We then average each fraction over questions with equal weight.

\paragraph{Shuffle location.}
Table~\ref{tab:hy4-local-retrieval}b uses all 486 traces with the original labels. The 21-token answer suffix consists of the marker \texttt{</think:opensource>}, two line breaks and the following text.
\begin{quote}\small
I need to choose exactly one of the listed options. The final answer in one letter is:
\end{quote}
We apply each hash head's fixed permutation in all Engram layers either at these 21 positions or at the 21 positions immediately before the marker. All other lookups use their original addresses. The input tokens stay identical across conditions.

\subsection{Implementing Adaptive Gating}
\label{app:gating-implementation}

\paragraph{Source of the weights.}
The weights in Appendix~\ref{app:adaptive-gating} come from a layer preceding each Engram module.
For Hy4-Flash, we take sparse attention weights from layers 1, 10, 18 and 30 for Engram layers 2, 12, 22 and 32, respectively. For both Qwen models, we use the absolute token mixing coefficients of the Gated DeltaNet recurrence~\citep{yang2025gateddelta} in layer 1 for Engram in layer 2.

\paragraph{Gaussian replacement.}
For each hash head, we estimate the mean and covariance of the embeddings over all table rows. We draw replacement embeddings from the resulting multivariate Gaussian and pass them through the same Engram module.

\paragraph{Pilot study.}
We compared three Gaussian fits on 64 MMLU-Pro questions, weighting Qwen4 and Hy4-Flash and eight CoT limits (0, 64, 128, 256, 512, 1,024, 2,048 and 4,096 tokens) equally. Accuracy averaged 61.91\% under \textit{Native}, 64.45\% and 64.65\% with Gaussians fitted to entries retrieved on calibration text under \textit{Native} and \textit{Shuffle}, respectively, and 64.84\% with the full-table fit. The full-table fit led the next best fit by two correct readouts and required no calibration text. We used it in Table~\ref{tab:engram-adaptive-gate}. The reported MMLU-Pro scores include these 64 questions. Appendix~\ref{app:stated-answers} gives the comparison on the other 936.

\subsection{Training a Small Engram Model}
\label{app:small-engram-training}

\paragraph{Model configurations.}
Both models use a 300M-parameter decoder-only Transformer with 16 layers, a hidden size of 1,024, 16 attention heads, and four residual streams. The SwiGLU intermediate size is 2,688. We tie the 384-dimensional input and output embeddings. In the Engram model, we add a 100M-parameter module before self-attention in the second layer. It retrieves bigram and trigram embeddings using eight hash heads per order and 64-dimensional table entries. The four streams share a value projection and use separate keys and gates. The causal convolution has a kernel size of 4 and a dilation of 3.

\paragraph{Training protocol.}
We train each model for one epoch on approximately 10B tokens. We draw 8B tokens from the \texttt{sample-10BT} subset of FineWeb-Edu~\citep{lozhkov2024finewebedu}, 1.5B from the November 2023 English Wikipedia dump~\citep{wikipedia2023english}, and 0.5B from the \texttt{finemath-4plus} subset of FineMath~\citep{benallal2025smollm2}. We use a sequence length of 2,048 and a global batch size of 262,144 tokens for a total of 38,147 updates. We use AdamW with 800 warmup steps and cosine decay. The peak learning rate is $10^{-3}$ for the Engram lookup table and $5\times10^{-4}$ for all other parameters.

\paragraph{Tracking shared components.}
We evaluate both models at 81 points from initialization through the final update. For the Engram model, we use two fixed, disjoint sets of 32,768 validation tokens each. We estimate each stream's mean on the first set and compute $S_i$ from Appendix~\ref{app:shared-components} on the second, without swapping the sets. As in Figure~\ref{fig:shared-components}, we average the four stream scores with equal weights. We do this separately for \textbf{Post-Conv} and \textbf{Final}.

For the cosine similarities in Figure~\ref{fig:training-dynamics}, we replay the first set at seven saved checkpoints after initialization. The convolutional weights start at zero, so both the cosine and the shared energy of \textbf{Post-Conv} are undefined at initialization.

\clearpage
\section{Licences}
\label{app:licences}

Table~\ref*{tab:licences} lists the licences reported by the model and dataset publishers. Individual questions and documents may carry separate rights, as the TriviaQA authors note.

\begin{table}[!ht]
\centering
\footnotesize
\renewcommand{\arraystretch}{1.12}
\begin{tabular*}{\columnwidth}{@{\extracolsep{\fill}}ll@{}}
\toprule
\textbf{Model} & \textbf{Licence} \\
\midrule
Qwen3.8-Flash-Next & Qwen Community 1.0 \\
Qwen4-35B-A3B & Apache 2.0 \\
DeepSeek-V4.1-Flash-1017 & MIT \\
Hy4-Flash & Tencent Hy License 1.0 \\
\midrule
\textbf{Dataset} & \textbf{Licence} \\
\midrule
TriviaQA & Apache 2.0 \\
MMLU-Pro & MIT \\
GPQA-Diamond & CC BY 4.0 \\
WikiText-103 & CC BY-SA 4.0 \\
FineWeb-Edu & ODC-By 1.0 \\
English Wikipedia & CC BY-SA and GFDL \\
FineMath & ODC-By 1.0 \\
\bottomrule
\end{tabular*}
\caption{Licences for the pretrained checkpoints and datasets used in our experiments.}
\label{tab:licences}
\end{table}

We obtained GPQA-Diamond via ModelScope and report the licence specified by the original authors.

For WikiText, we follow the licence section of the dataset card. Its metadata instead lists CC BY-SA 3.0 and GFDL. The English Wikipedia card lists CC BY-SA 3.0, while Wikimedia specifies 4.0. Some passages are available only under CC BY-SA.

For FineWeb-Edu and FineMath, ODC-By covers the databases. The Common Crawl terms also apply.

\end{document}